\documentclass[10pt,twocolumn,letterpaper]{article}

\usepackage[pagenumbers]{cvpr}  %

\usepackage{cuted} %

\usepackage{currfile} %

\usepackage{caption} %

\usepackage{xspace}
\newcommand{\method}{TP-WM\xspace}
\newcommand{\methodfull}{Trajectory Prior World Model\xspace}

\usepackage{algorithm}
\usepackage{algpseudocode}

\definecolor{cvprblue}{rgb}{0.21,0.49,0.74}
\usepackage[pagebackref,breaklinks,colorlinks,allcolors=cvprblue]{hyperref}

\def\confName{CVPR}
\def\confYear{2027}

\title{Planning Far by Imagining Near: Long-Horizon Control with Short-Horizon World Models}

\author{Shilong Xiang$^{1}$ \quad Kevin Zhang$^{1}$ \quad Zirui Zhang$^{1}$ \quad Yibin Wang$^{1}$ \quad Ruoshi Liu$^{2}$ \quad Chengzhi Mao$^{1}$\\[0.4em]
$^{1}$Rutgers University \qquad $^{2}$University of Maryland}

\begin{document}
\maketitle
\begin{strip}
\centering
\includegraphics[width=\textwidth]{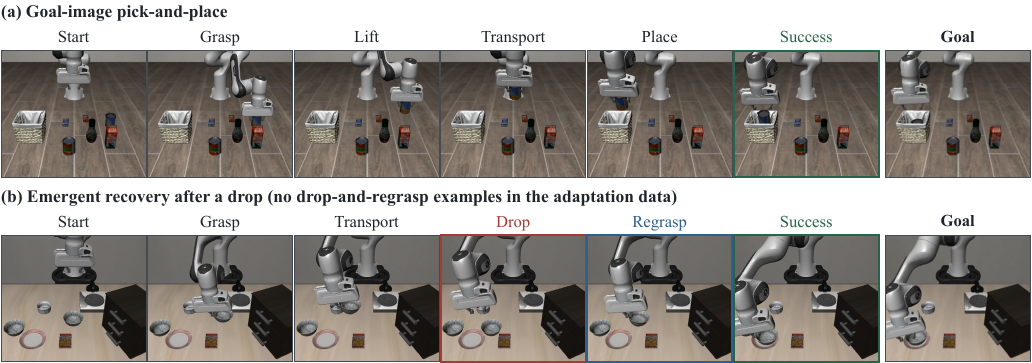}
\captionsetup{hypcap=false}
\captionof{figure}{\textbf{From short-horizon prediction to full-episode robot manipulation.} \method jointly learns a world model and a trajectory diffusion prior: denoising the trajectory between a start and goal trains their shared visual planning space. During execution, the same prior regenerates local subgoals from new observations, connecting short action searches across the task. With four to five demonstrations per task after cross-embodiment pretraining, \method completes full LIBERO pick-and-place episodes (top). It also recovers from an object drop to finish placement (bottom), despite the absence of drop-and-regrasp examples in its few-shot adaptation data. Sequences show actual execution; goal images appear on the right. These results suggest that learning to imagine intermediate goals can enable long-horizon behavior from short-horizon world models.}
\captionsetup{hypcap=true}
\label{fig:teaser}
\end{strip}

 \begingroup
\setlength{\parskip}{0pt} %
\begin{abstract}
We introduce \methodfull (\method), a framework that learns which intermediate visual goals to pursue. Long-horizon planning with world models is expensive and error-prone, while short-horizon planning can miss the steps needed to reach distant goals. Instead of predicting an entire trajectory, our approach learns a denoising prior that imagines an intermediate subgoal and future keyframes from the current observation and goal image. The same prior serves two purposes. During training, it improves the visual representations learned by an action-conditioned world model. During execution, it proposes subgoals that guide short-horizon action planning. By repeatedly updating these subgoals from new observations, the model can plan toward distant goals without knowing how long the task will take. Experiments across three navigation and manipulation benchmarks show 70.3\% average success, compared with 55.1\% for the strongest baseline. With only four to five demonstrations per task, our approach achieves 59.5–75.6\% success on two full-episode manipulation benchmarks, substantially outperforming goal-conditioned behavior cloning (35.6–35.7\%). Although the model is never shown recovery examples during adaptation, we observe it regrasping an object dropped during execution. These results suggest that learning to imagine intermediate goals can enable long-horizon behavior from short-horizon world models.

\end{abstract}

\par
\endgroup
\section{Introduction}
\label{sec:intro}

A goal image tells a robot what success looks like, but not what it should do next. To move an object to its desired location, a robot may first need to reach, grasp, and lift it. These preparatory actions may make little immediate progress toward the final goal, even though the task cannot succeed without them. World models (WMs) offer a way to reason about such actions by learning their consequences from offline experience, enabling planning toward new goals at test time~\cite{dinowm,pldm,vjepa2}. However, planning far enough ahead to recognize the value of a grasp requires long action rollouts, which are computationally expensive and accumulate prediction errors~\cite{hvf,gcp}. Planning only a few steps ahead is cheaper, but may overlook the preparatory actions needed for success. How can a robot plan toward a distant goal without predicting every action along the way?

One way to bridge this gap is to break a distant goal into intermediate visual goals. Instead of searching over long action sequences, a world model could plan locally toward a nearby goal that is informed by the final outcome. The challenge is that the best next step may not make immediate progress toward the final goal. Existing approaches address this problem with manually specified subgoal images~\cite{vjepa2,vjepa21} or hierarchical search over intermediate states~\cite{hwm,hjepa,idwm}. Generative trajectory priors offer another possibility: learning to imagine intermediate states directly~\cite{diffuser,hdiffuser,ldp,hdflow,leflow}. However, these methods commonly generate fixed-length trajectories that assume when the final goal will be reached. We instead ask: \emph{how can a world model use a distant goal to guide its next few actions?}

We introduce \methodfull (\method), a framework for planning far by imagining near. Our key idea is to use the distant goal to guide imagination of the nearby future. Given the current observation and a goal image, our approach learns a denoising prior that jointly generates a short-horizon visual subgoal and relative keyframes toward the final goal. The keyframes provide a global view of the task, helping the prior imagine a nearby state that makes progress toward a distant goal. Unlike fixed-length trajectory generation, only the nearby subgoal is assigned a fixed temporal offset; the final goal has no assumed arrival time. By repeatedly imagining new subgoals from each observation, the robot can connect short action searches into long-horizon behavior.

Our approach uses imagination for two purposes. During training, the denoising objective and local dynamics prediction jointly learn a visual representation shared with an action-conditioned world model. During execution, the same prior imagines subgoals in this learned space, which the world model uses to guide short-horizon action planning. Thus, imagination not only guides where the robot should go next, but also helps learn the visual space in which it plans. This allows a short-horizon world model to pursue distant goals without predicting the entire action trajectory.

Experiments across three navigation and manipulation benchmarks show that \method achieves 70.3\% average success, compared with 55.1\% for the strongest baseline. Ablations show the importance of using the denoising prior for both representation learning and subgoal generation. After cross-embodiment pretraining~\cite{oxe,abc}, our approach also adapts to full-episode manipulation from final goal images using only four to five demonstrations per task. On two LIBERO evaluation suites~\cite{libero}, it achieves 59.5--75.6\% success, compared with 35.6--35.7\% for matched goal-conditioned behavior cloning, while HWM~\cite{hwm} achieves zero success under the same pretraining and adaptation setting. Although the model is not shown recovery examples during adaptation, we observe it regrasping an object dropped during execution and completing the task (\cref{fig:teaser,fig:libero_recovery}). These results suggest that long-horizon planning need not require long-horizon prediction: world models can plan locally when learned imagination provides useful intermediate goals.

\section{Related Work}
\label{sec:related_work}

\paragraph{World models for visual control.}
Visual foresight combines action-conditioned video prediction with model predictive control~\cite{visualforesight}, while latent world models learn compact states and dynamics for control~\cite{planet,tdmpc}.
Goal-image planners extend this approach to reward-free offline control, using pretrained visual features or learning state encodings jointly with dynamics~\cite{dinowm,pldm,lewm}.
Value, temporal, and geometric objectives further structure how states are compared with a goal~\cite{vip,tdjepa,ts}.

\paragraph{Generative and hierarchical planning.}
Latent motor plans capture diverse goal-conditioned behaviors from play~\cite{playlmp}, while diffusion planners model state--action trajectories~\cite{diffuser}.
Goal-conditioned predictors~\cite{gcp}, visual subgoal optimization~\cite{hvf}, and hierarchical diffusion~\cite{hdiffuser} decompose long tasks into shorter planning problems.
Visual planners turn generated futures into actions through inverse models, goal-conditioned policies, or model-based search~\cite{unipi,susie,pilot,diffusionforcing,hecrl}.
Latent variants generate trajectories in encoded state spaces~\cite{ldp,hdflow}; LeFlow generates fixed-length paths on a frozen world model and decodes them into actions~\cite{leflow}.
Hierarchical world models span multiple temporal scales~\cite{hwm,hjepa}, while learned subgoal models guide local action search~\cite{ffjepa}.
ID-WM searches over locally generated transitions and replans without a fixed task horizon~\cite{idwm}.
Our prior uses the current state and final goal to jointly generate a local subgoal and keyframes describing the intervening behavior.
Trajectory denoising also trains the representation used by the local world model.

\paragraph{Generative representation learning.}
Masked trajectory recovery learns representations that support dynamics prediction and control~\cite{mtm}.
Diffusion decoders and jointly learned latent priors allow generative objectives to supervise the representation itself~\cite{diffae,lsgm,ul}.
Action denoising~\cite{diffpolicy}, predictive video features~\cite{vpp}, and future-latent alignment~\cite{flare} also support visual robot policies.
Joint video--action models learn to generate future observations and actions~\cite{uva,uwm}.
Recent world models learn state encodings through diffusion or flow-based prediction~\cite{jedi,epicwm,latentforesight,qantara},
and NFWM trains an invertible flow encoder by exact observation likelihood, removing the need for anti-collapse regularization~\cite{nfwm}.
We use endpoint-conditioned trajectory denoising to supervise the visual state space shared by local prediction and goal-directed planning.

\section{Method}
\label{sec:method}

\begin{figure*}[t]
\centering
\begin{minipage}[c]{0.75\textwidth}
\includegraphics[width=\linewidth]{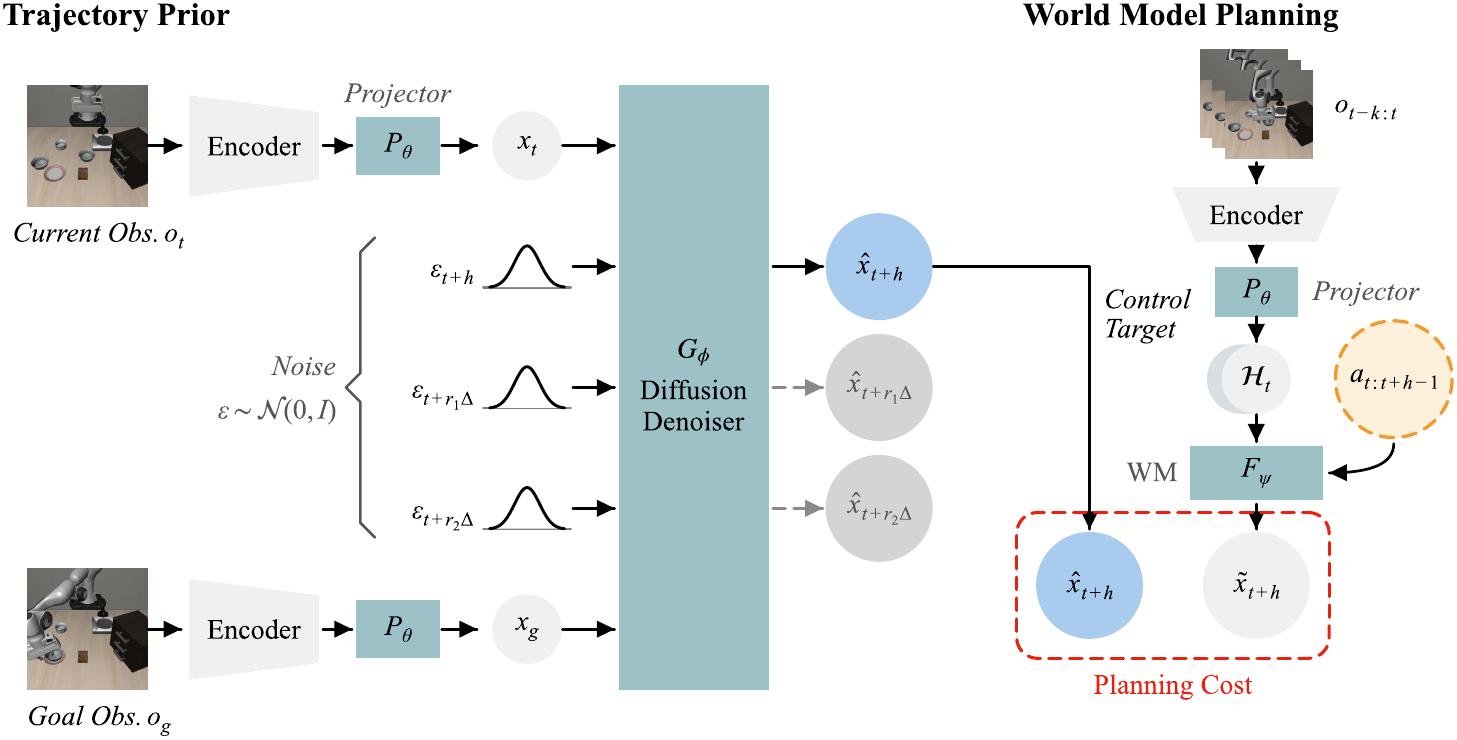}
\end{minipage}\hfill
\begin{minipage}[c]{0.235\textwidth}
\caption{\textbf{Architecture of \method.}
Given the current observation $o_t$ and a goal observation $o_g$, the trajectory prior $G_\phi$ denoises a short-horizon subgoal $\hat x_{t+h}$ jointly with relative keyframes $\hat x_{t+r_k\Delta}$ toward the goal.
The world model $F_\psi$ predicts the outcome $\tilde x_{t+h}$ of a candidate action block $a_{t:t+h-1}$ from the observed history $\mathcal H_t$, and the block is optimized toward the subgoal.
Both operate on codes from a frozen encoder and the learned projector $P_\theta$; the subgoal is regenerated after each executed block.}
\label{fig:method}
\end{minipage}
\end{figure*}

\paragraph{Overview.}
Given offline trajectories of images $o_t$, proprioception $q_t$, and actions $a_t$, we seek to control an agent toward a goal image $o_g$.
\method couples a goal-conditioned denoising prior over trajectories with a local action-conditioned world model (\cref{fig:method}).
The prior serves two purposes: its denoising objective helps learn the visual representation shared with the world model, and at inference it imagines, by sampling, the nearby subgoals toward which the world model evaluates candidate actions.

Both models operate on a learned code $x_t=(s_t,g_t)$, where $s_t=P_\theta(\bar E(o_t))$ projects standardized patch features of a frozen DINOv2 backbone~\cite{dinov2} to spatial codes and $g_t=H(s_t)$ summarizes each camera view with a shared head.

\subsection{Goal-Conditioned Trajectory Prior}
\label{sec:trajectory_denoising}

Preparatory steps such as a grasp are only recognizable in the context of the rest of the task.
We therefore denoise the next subgoal jointly with keyframes spanning the remainder of the task, so that later behavior shapes a subgoal within the controller's short horizon (\cref{fig:method}, left).

For a training segment from $x_t$ to $x_{t+\Delta}$, the prior reconstructs the codes $X=\{x_{t+h}\}\cup\{x_{t+r_k\Delta}\}_k$, where $h$ is the local control horizon and $r_k\in(0,1)$ are fixed relative positions.
The span $\Delta$ selects frames but is not an input, so the prior receives no estimate of the task horizon.
Since many paths connect the same endpoints, we model their distribution with conditional diffusion~\cite{ddpm}: a diffusion Transformer $G_\phi$~\cite{dit} predicts the clean codes~\cite{jit} from their corrupted version at noise level $u$,
\begin{equation}
    \mathcal L_{\mathrm{diff}}=\mathbb E_{u,\varepsilon}\big\|
    G_\phi(\alpha_uX+\sigma_u\varepsilon,\,u;\,x_t,x_{t+\Delta},q_t)-X\big\|^2,
    \label{eq:diffusion_loss}
\end{equation}
with $\varepsilon\sim\mathcal N(0,I)$ and $\alpha_u^2+\sigma_u^2=1$.
The endpoints and current proprioception remain clean conditions throughout.

\subsection{Local Action-Conditioned World Model}
\label{sec:latent_planning}

To evaluate actions toward a subgoal, an action-conditioned Transformer $F_\psi$~\cite{dinowm,pldm} predicts the spatial code after a length-$h$ action block from the recent history $\mathcal H_t$ of codes, proprioception, and actions:
\begin{equation}
    \mathcal L_{\mathrm{dyn}}=\mathbb E\big\|
    F_\psi(\mathcal H_t,a_{t:t+h-1})-\operatorname{sg}(s_{t+h})\big\|^2,
    \label{eq:dynamics_loss}
\end{equation}
where $\operatorname{sg}$ stops gradients through the future target; the model also predicts the future proprioception.

Generated subgoals become objectives for action search, so their representation must also support dynamics prediction.
We therefore train all modules jointly on $\mathcal L_{\mathrm{dyn}}+\mathcal L_{\mathrm{diff}}+\mathcal L_{\mathrm{rec}}$, where $\mathcal L_{\mathrm{rec}}$ is the reconstruction error of two training-only decoders that recover the frozen backbone features from perturbed spatial codes and from global summaries, preserving visual information in the learned space.
Dynamics gradients reach $P_\theta$ through observed inputs; denoising gradients reach $P_\theta$ and $H$ through corrupted codes, clean targets, and endpoint conditions.
The same objective is used for benchmark training, robot pretraining, and few-shot adaptation; architecture and optimization details are in the supplementary material.

\subsection{Closed-Loop Planning with Subgoals}
\label{sec:subgoal_planning}

At inference, we alternate between generating a subgoal and planning actions toward it (\cref{fig:method}).
In each cycle, DDIM~\cite{ddim} samples $\hat X$ conditioned on the latest observation, proprioception, and the goal code $x_g$.
Only the spatial code $\hat s_{t+h}$ of the fixed-offset slot serves as the subgoal; the keyframes provide context for its generation.
Writing $\tilde s(a)=F_\psi(\mathcal H_t,a)$ for the predicted outcome of a block $a$, we optimize with the cross-entropy method (CEM)~\cite{cem}
\begin{equation}
    a^\star=\arg\min_a\;
    d\big(\tilde s(a),\hat s_{t+h}\big)
    +\beta\,d\big(H(\tilde s(a)),g_g\big),
    \label{eq:subgoal_plan}
\end{equation}
where $d$ is a normalized distance and the optional global term compares the predicted summary with the goal summary $g_g$.
Each term is divided by its value at the current state, fixed during the search; we set $\beta=0$ for manipulation.
Distance definitions are in the supplementary material.

After executing $a^\star$ in full, we observe the environment and regenerate the subgoal from the state actually reached, so the next subgoal responds to execution errors while the local horizon stays fixed.

\section{Experiments}
\label{sec:experiments}

Our experiments answer three questions.
(i)~Does \method improve goal-image planning across navigation and manipulation benchmarks?
(ii)~Can it solve complete manipulation episodes from a final goal image, and how do pretraining and adaptation data affect success?
(iii)~How much do denoising supervision and generated subgoals each contribute, and which design choices matter?

\subsection{Experimental Setup}
\label{sec:experimental_setup}

\subsubsection{Segment-Level Benchmarks}

\paragraph{Benchmarks.}
We evaluate navigation in TwoRoom and manipulation in PushT and Cube.
Each model trains on its benchmark's offline data.
For PushT and TwoRoom, we follow the trajectory-based start--goal construction of Temporal Straightening~\cite{ts} and LeWorldModel~\cite{lewm}, respectively.
We use goal offsets of 75 steps for PushT and 50 for TwoRoom, expanding their 50-task evaluations to 200 tasks each to reduce sensitivity to task sampling.
Cube retains H-JEPA's 50 grasp-centered tasks~\cite{hjepa}.

\paragraph{Baselines.}
We compare with four latent planners.
\textbf{LeWorldModel (LeWM)}~\cite{lewm} jointly learns an encoder and action-conditioned predictor from pixels, using Gaussian regularization to prevent collapse.
\textbf{Temporal Straightening (TS)}~\cite{ts} learns a representation and predictor with an explicit trajectory-curvature penalty.
\textbf{Hierarchical World Models (HWM)}~\cite{hwm} plans across temporal scales in a shared latent space.
\textbf{H-JEPA}~\cite{hjepa} additionally learns a distinct state representation at each level of its hierarchy.
Both hierarchical planners use latent-action prior initialization.

\paragraph{Evaluation.}
All methods share start--goal pairs sampled from short trajectory segments and receive the same interaction budget.
We report success under each environment's goal test, checked throughout execution.
The interaction budget equals the temporal goal offset, and each CEM search uses 300 candidates, 30 elites, and 30 iterations; methods keep their own control horizons and replanning cadence.

\begin{figure*}[t]
\centering
\includegraphics[width=1.0\textwidth]{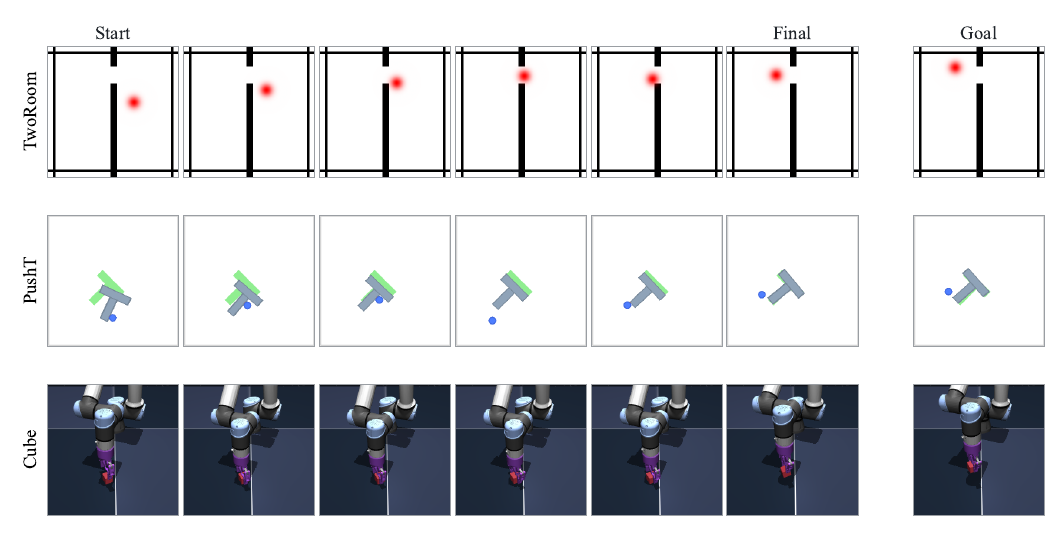}
\caption{\textbf{Closed-loop execution on the three benchmarks.} Each row shows one evaluation task from the start state to the final observation, with the goal image on the right. The subgoal is regenerated after every five-step action block. The TwoRoom agent routes through the doorway, the PushT block is first rotated and then pushed onto its target, and the Cube arm descends, grasps, and lifts.}
\label{fig:benchmark_rollouts}
\end{figure*}

\subsubsection{Full-Episode Manipulation on LIBERO}

\paragraph{Protocol.}
LIBERO~\cite{libero} is a simulation benchmark for lifelong robot learning.
We evaluate complete pick-and-place tasks in its Spatial and Object suites, which vary spatial layouts and target objects, respectively; each task requires grasping, transporting, and placing the target object.
We reset each episode to a held-out demonstration's initial state and use its final external and wrist images as the only goal; no intermediate goal images are provided.
Evaluation uses 42 Spatial and 45 Object episodes, with matched initial states and goals across methods.
Following OpenVLA~\cite{openvla}, we cap rollouts at 220 and 280 steps, respectively, allowing extra time beyond each suite's longest training demonstration.

\paragraph{Pretraining.}
Pretraining draws on a cross-embodiment mixture of 24 datasets, combining 23 from Open X-Embodiment~\cite{oxe} with a subset of ABC's bimanual YAM demonstrations~\cite{abc}.
Validity masks and per-source view handling accommodate the different camera and control interfaces.

\paragraph{Few-shot adaptation.}
The robot-pretrained planner is adapted to LIBERO with 10\% of the demonstrations in each suite, corresponding to four to five demonstrations per task.

\paragraph{Baselines.}
The \textbf{no-pretraining} baseline trains \method from scratch with the same few-shot data and update budget.
\textbf{Behavior cloning (BC)} uses a goal-conditioned Diffusion Policy~\cite{diffpolicy} with the same frozen backbone, robot inputs, data, and update budgets as \method during pretraining and fine-tuning.
\textbf{HWM}~\cite{hwm} has the highest mean success among the baselines in \cref{tab:planning}.
It receives the same cross-embodiment input processing and matches \method's pretraining and fine-tuning data and update budgets.
Full configurations and selection procedures are in the supplementary material.

\subsection{Main Results}
\label{sec:planning_results}

\subsubsection{Planning on Trajectory Segments}
\method achieves the highest mean success across all three benchmarks (\cref{tab:planning}).
On PushT-75, success reaches 39.3\%, compared with 21.8\% for HWM, the strongest baseline on this task.
Cube-20 and TwoRoom-50 follow at 86.0\% and 85.7\%, against 78.0\% for H-JEPA and 73.3\% for TS, respectively.
Mean success across the three benchmarks is 70.3\%, exceeding HWM's 55.1\% by 15.2 percentage points.
\Cref{fig:benchmark_rollouts} shows one executed task per benchmark: after each action block, the prior regenerates its trajectory from the current observation, and CEM tracks the short-horizon spatial subgoal.

\begin{table}[t]
\centering
\small
\setlength{\tabcolsep}{3pt}
\newcommand{\std}[1]{{\scriptsize$\pm$#1}}
\begin{tabular}{lcccc}
\toprule
& \multicolumn{4}{c}{Success (\%) $\uparrow$} \\
\cmidrule(lr){2-5}
Method & PushT & Cube & TwoRoom & Average \\
Horizon & 75 & 20 & 50 & --- \\
\midrule
TS & 3.2 \std{1.5} & 29.3 \std{4.2} & 73.3 \std{2.3} & 35.3 \\
LeWM & 9.7 \std{0.3} & 41.3 \std{6.4} & 71.8 \std{2.4} & 40.9 \\
H-JEPA & 13.5 \std{3.6} & 78.0 \std{5.3} & 59.0 \std{3.1} & 50.2 \\
HWM & 21.8 \std{0.3} & 74.0 \std{5.3} & 69.5 \std{1.3} & 55.1 \\
\textbf{\method (Ours)} & \textbf{39.3} \std{1.3} & \textbf{86.0} \std{2.0} & \textbf{85.7} \std{2.8} & \textbf{70.3} \\
\bottomrule
\end{tabular}
\caption{\textbf{Goal-image planning across navigation and manipulation.} We report success rate as mean $\pm$ standard deviation over three training seeds. All methods receive the same start--goal tasks and interaction budget, and Horizon denotes the goal offset in environment steps. \method achieves the best result on every benchmark and improves the average by 15.2 points over the strongest baseline.}
\label{tab:planning}
\end{table}

\subsubsection{From Segment Planning to Full Episodes}
From the final goal image alone, \method completes 59.5\% of Spatial and 75.6\% of Object episodes (\cref{tab:libero}).
HWM, the strongest baseline on the segment benchmarks, achieves 0.0\% on both suites under the same cross-embodiment pretraining, few-shot adaptation, and evaluation protocol.
Since HWM has been reported to solve real-robot pick-and-place from a single goal image~\cite{hwm}, this failure concerns the few-shot transfer setting rather than hierarchical planning in general.
Pretraining improves \method over training from scratch on both suites, and the pretrained planner exceeds BC by 23.8 and 40.0 percentage points, respectively, under matched pretraining and adaptation data.

\begin{table}[t]
\centering
\small
\setlength{\tabcolsep}{5pt}
\begin{tabular}{lcc}
\toprule
Method & \multicolumn{2}{c}{Success (\%)} \\
\cmidrule(lr){2-3}
& Spatial & Object \\
\midrule
HWM, pretrained & 0.0 & 0.0 \\
BC, pretrained & 35.7 & 35.6 \\
\method (Ours), no pretraining & 31.0 & 51.1 \\
\textbf{\method (Ours), pretrained} & \textbf{59.5} & \textbf{75.6} \\
\bottomrule
\end{tabular}
\caption{\textbf{Full-episode manipulation on LIBERO.} We report success rate on 42 Spatial and 45 Object held-out episodes, where each method receives only the final goal images and is adapted with 10\% of the demonstrations, or four to five per task. Under matched pretraining and adaptation, HWM fails on every episode, whereas \method outperforms both the scratch control and pretrained BC on both suites.}
\label{tab:libero}
\end{table}

\begin{figure}[t]
\centering
\includegraphics[width=\linewidth]{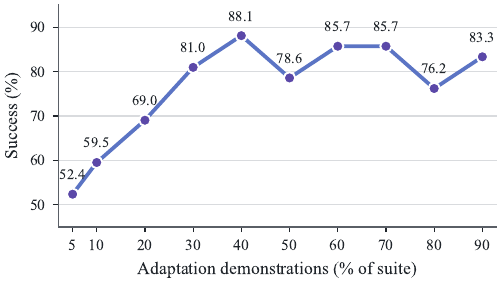}
\caption{\textbf{Success versus adaptation data on LIBERO-Spatial.} We adapt the pretrained \method with 5--90\% of the suite's demonstrations under a fixed update budget and evaluate on the same 42 held-out episodes. Success rises from 52.4\% to 88.1\% at 40\% and remains between 76.2\% and 85.7\% with more data.}
\label{fig:libero_spatial_fraction}
\end{figure}

\paragraph{Success grows with adaptation data.}
The pretrained planner continues to improve as more task-specific demonstrations become available (\cref{fig:libero_spatial_fraction}).
On LIBERO-Spatial, we vary the adaptation set from 5\% to 90\% of the suite's demonstrations with all else fixed.
Success rises from 52.4\% with two demonstrations per task to 88.1\% at 40\%, then levels off between 76.2\% and 85.7\%; we attribute the non-monotonic steps to single-seed variance on 42 episodes.

\subsection{Representation Analysis}
\label{sec:representation}

\begin{figure}[t]
\centering
\includegraphics[width=\linewidth]{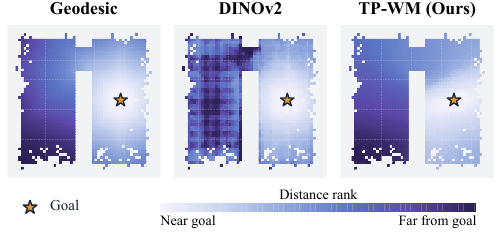}
\caption{\textbf{Representation geometry in TwoRoom.} We plot the rank-normalized distance from every recorded state to a fixed goal (star) under the grid geodesic, frozen DINOv2 patch features, and the global summaries of \method. The learned distances follow the route through the doorway more closely than DINOv2, indicating that the representation reflects which states are traversably connected.}
\label{fig:representation_geometry}
\end{figure}

Planning toward distant goals requires distances that reflect reachability rather than appearance.
In TwoRoom, visually nearby states can be separated by a wall.
\Cref{fig:representation_geometry} compares distances to a fixed goal in frozen DINOv2 features and our global summaries against shortest paths on a grid of recorded positions.
We measure how well representation distances agree with shortest traversable path lengths using Spearman correlation, overall and on the half of pairs with longer paths.
The learned representation improves overall correlation from 0.88 to 0.91 and long-range correlation from 0.39 to 0.77 (\cref{tab:representation_geometry}).
The larger gain for distant states indicates that it captures path structure beyond local visual similarity.

\begin{table}[!t]
\centering
\small
\setlength{\tabcolsep}{8pt}
\begin{tabular}{lcc}
\toprule
Representation & \multicolumn{2}{c}{\shortstack{Latent distance vs.\\shortest path length\\Spearman correlation $\uparrow$}} \\
\cmidrule(lr){2-3}
 & Overall & Long-range \\
\midrule
DINOv2 & 0.88 & 0.39 \\
\textbf{\method (Ours)} & \textbf{0.91} & \textbf{0.77} \\
\bottomrule
\end{tabular}
\caption{\textbf{Long-range structure in the learned representation.} We report the Spearman correlation between latent distance and shortest-path length over sampled TwoRoom state pairs, using all pairs (Overall) and the half with longer paths (Long-range). The gain over DINOv2 is concentrated on distant pairs, where correlation rises from 0.39 to 0.77, so the learned space captures connectivity beyond local visual similarity.}
\label{tab:representation_geometry}
\end{table}

\begin{figure*}[t]
\centering
\includegraphics[width=1.0\textwidth]{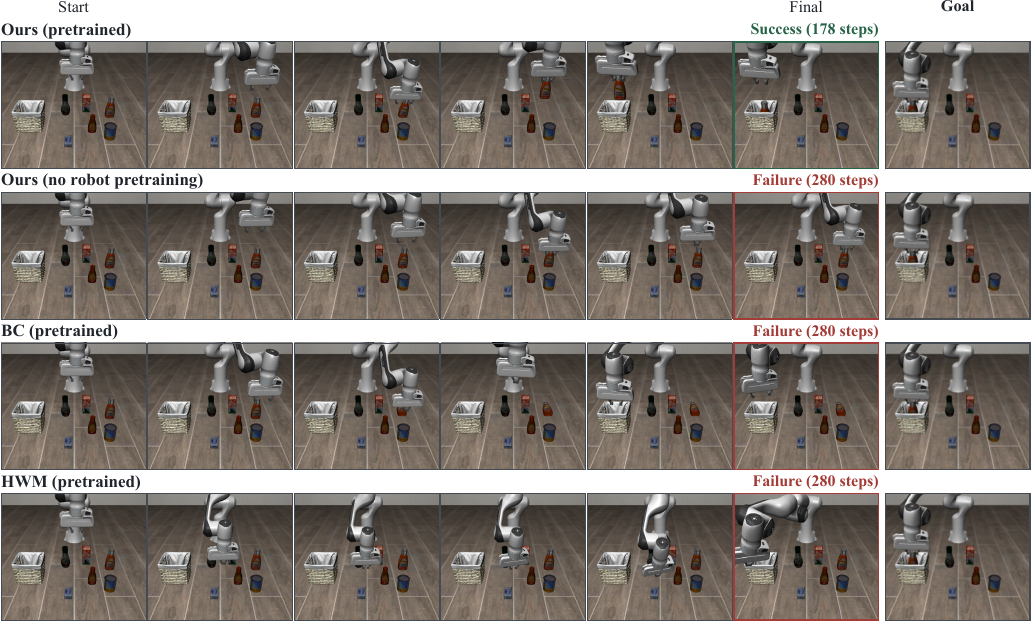}
\caption{\textbf{Side-by-side execution on a LIBERO-Object task.} All methods start from the same initial state and goal. Columns show execution at matched environment steps, and the Final column shows each terminal state within the 280-step budget. Only the pretrained \method places the ketchup bottle in the basket.}
\label{fig:libero_qualitative}
\end{figure*}

\subsection{Ablation and Analysis}
\label{sec:mechanism}

All ablations use a single training seed; checkpoint-based controls reuse the corresponding full-model checkpoint.

\paragraph{The prior contributes through supervision and subgoals.}
We separate the two roles of the trajectory prior in TwoRoom (\cref{tab:prior_control}).
\emph{No trajectory diffusion} removes the prior entirely: the model learns without denoising supervision and plans directly toward the final goal, reaching 45.0\% against 88.5\% for the full model.
\emph{No subgoals} isolates the second role: we reuse the full checkpoint and replace each generated spatial subgoal with the final goal code, leaving all learned weights and the global goal term unchanged.
Success drops to 73.5\%, so generated subgoals add 15 points with the learned model held fixed, and the remaining gain comes from denoising supervision during learning.

\begin{figure*}[t]
\centering
\includegraphics[width=\textwidth]{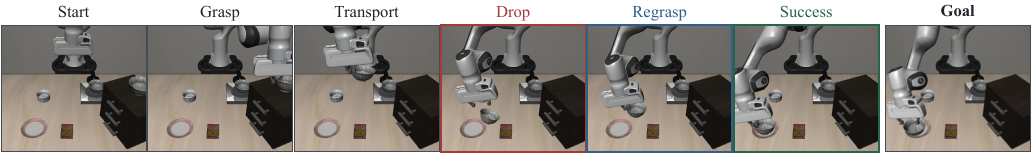}
\caption{\textbf{Recovery after an object drop on LIBERO-Spatial.} The pretrained \method drops the bowl while transporting it from the cabinet, returns to grasp it again, and completes placement on the plate shown in the goal image on the right. None of the adaptation demonstrations contains a drop followed by a regrasp.}
\label{fig:libero_recovery}
\end{figure*}

\begin{table}[t]
\centering
\small
\setlength{\tabcolsep}{8pt}
\begin{tabular}{lc}
\toprule
Configuration & Success (\%) \\
\midrule
No trajectory diffusion & 45.0 \\
No subgoals & 73.5 \\
Full model & \textbf{88.5} \\
\bottomrule
\end{tabular}
\caption{\textbf{Contribution of the trajectory prior on TwoRoom-50.} Removing the prior entirely lowers success from 88.5\% to 45.0\%. Reusing the full checkpoint but planning toward the final goal instead of generated subgoals yields 73.5\%, so generated subgoals account for 15 points with the learned model held fixed, and denoising supervision accounts for the rest.}
\label{tab:prior_control}
\end{table}

\begin{figure}[t]
\centering
\includegraphics[width=\linewidth]{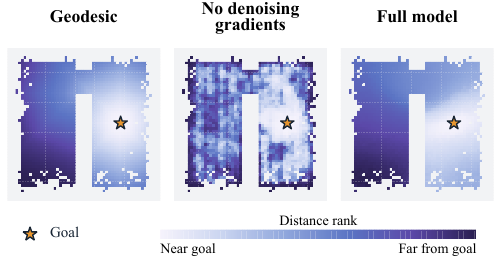}
\caption{\textbf{Effect of denoising supervision on the representation.} We use the same goal, state grid, and rank normalization as \cref{fig:representation_geometry}. When denoising gradients are blocked, the distance landscape no longer follows the route through the doorway, and retaining them restores this traversable structure.}
\label{fig:denoising_geometry}
\end{figure}

\paragraph{Denoising supervision improves representations for planning.}
To measure the first role directly, \emph{No denoising gradients} blocks all diffusion-loss paths to the spatial projector and global head while the prior still trains and supplies subgoals.
Since the predictor and prior also adapt, this control measures the joint effect of denoising supervision on the shared representation.
Retaining gradients improves success by 27.5 percentage points and strengthens distance alignment, especially for distant pairs (\cref{tab:ablation}).
The distance landscape with gradients follows the route through the doorway more closely than without them (\cref{fig:denoising_geometry}).

\begin{table}[t]
\centering
\small
\setlength{\tabcolsep}{4pt}
\begin{tabular}{lccc}
\toprule
Configuration & Success (\%) & \multicolumn{2}{c}{\shortstack{Latent distance vs.\\shortest path length\\Spearman correlation $\uparrow$}} \\
\cmidrule(lr){3-4}
 & & Overall & Long-range \\
\midrule
Full model & \textbf{88.5} & \textbf{0.91} & \textbf{0.77} \\
No denoising gradients & 61.0 & 0.50 & 0.24 \\
\bottomrule
\end{tabular}
\caption{\textbf{Denoising supervision and planning on TwoRoom-50.} The control blocks all diffusion-loss gradients to the projector and global head, while the prior still trains and supplies subgoals. Correlation columns follow \cref{tab:representation_geometry}. Retaining the gradients raises success from 61.0\% to 88.5\% and long-range correlation from 0.24 to 0.77.}
\label{tab:ablation}
\end{table}

\paragraph{Predicting clean codes improves planning.}
We compare clean-code ($x$), velocity ($v$)~\cite{vprediction}, and noise ($\epsilon$)~\cite{ddpm} prediction on TwoRoom-50, fixing the corruption schedule, loss weights, and sampler.
$x$-prediction achieves 88.5\% success, compared with 81.5\% for $v$ and 59.0\% for $\epsilon$ (\cref{tab:prior_target}).
Our shifted schedule emphasizes low signal-to-noise levels, where converting $\epsilon$ predictions to clean codes amplifies errors by $\sigma_u/\alpha_u$, which may explain its larger drop.

\begin{table}[t]
\centering
\small
\setlength{\tabcolsep}{8pt}
\begin{tabular}{lc}
\toprule
Denoising target & Success (\%) \\
\midrule
$\epsilon$-prediction & 59.0 \\
$v$-prediction & 81.5 \\
$x$-prediction (ours) & \textbf{88.5} \\
\bottomrule
\end{tabular}
\caption{\textbf{Denoising target on TwoRoom-50.} The three models share the corruption schedule, loss weights, and sampler. Predicting clean codes performs best, and $\epsilon$-prediction suffers most under our schedule, which emphasizes low signal-to-noise levels.}
\label{tab:prior_target}
\end{table}

\begin{figure}[t]
\centering
\includegraphics[width=\linewidth]{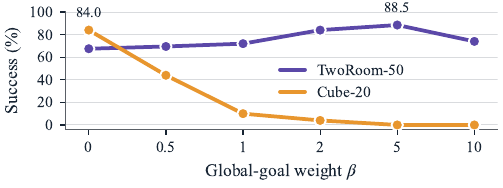}
\caption{\textbf{Effect of the global-goal weight $\beta$ in \cref{eq:subgoal_plan}.} We vary $\beta$ with checkpoints and evaluation tasks fixed. TwoRoom success rises from 67.5\% to 88.5\% at $\beta=5$, whereas Cube success falls from 84.0\% at $\beta=0$ to 44.0\% at $\beta=0.5$. The global term therefore aids navigation, while spatial subgoals suit contact-rich manipulation.}
\label{fig:beta_sweep}
\end{figure}

\paragraph{The two planning costs suit different tasks.}
We vary the global-goal weight $\beta$ in \cref{eq:subgoal_plan} with checkpoints and tasks fixed (\cref{fig:beta_sweep}).
In TwoRoom, the global term raises success from 67.5\% with the spatial cost alone to 88.5\% at $\beta=5$, consistent with its route-following geometry (\cref{fig:representation_geometry}), before declining to 74.0\% at $\beta=10$.
Cube behaves oppositely: the spatial cost alone achieves 84.0\%, and $\beta=0.5$ already lowers success to 44.0\%, because the arm moves toward the raised, open-gripper goal pose without first grasping the cube.
The global term therefore aids navigation, whereas spatial subgoals drive contact-rich manipulation.

\subsection{Qualitative Results on LIBERO}
\label{sec:recovery}

\paragraph{How the baselines fail.}
\Cref{fig:libero_qualitative} shows all methods on the same Object task: only pretrained \method completes it, placing the ketchup bottle in the basket in 178 steps.
All controls fail within the 280-step budget: without robot pretraining, the planner fails to pick up the bottle; pretrained BC knocks it over; pretrained HWM never touches it.

\paragraph{Recovery from execution errors.}
\method also recovers from errors absent from its adaptation data.
In \cref{fig:teaser,fig:libero_recovery}, with the bowl starting on the table and on a cabinet, the robot drops it during transport, grasps it again, and completes placement on the plate.
None of the 42 Spatial adaptation demonstrations contains such a recovery.
The prior regenerates subgoals from the observed state, so the planner adapts its next actions to the drop while retaining the final goal.
\label{sec:qualitative}

\section{Conclusion}
\label{sec:conclusion}

We presented \method, a framework for planning far by imagining near.
A denoising prior uses the distant goal to imagine a nearby subgoal with keyframes toward it, assigns no arrival time to the goal, and re-imagines the subgoal from each new observation.
The same prior serves two purposes: its denoising objective helps learn the visual space shared with an action-conditioned world model, and its subgoals guide short-horizon action planning in that space.
Ablations show that both purposes contribute to its gains on navigation and manipulation benchmarks.
After cross-embodiment pretraining, \method completes full LIBERO episodes from final goal images with four to five demonstrations per task and recovers from a drop absent from its adaptation data.
A short-horizon world model can thus pursue distant goals once it learns where to go next.

{
    \small
    \bibliographystyle{ieeenat_fullname}
    \bibliography{main}
}

\maketitlesupplementary
\appendix
\renewcommand{\thetable}{S\arabic{table}}
\renewcommand{\thefigure}{S\arabic{figure}}
\renewcommand{\thealgorithm}{S\arabic{algorithm}}
\setcounter{table}{0}
\setcounter{figure}{0}
\setlength{\floatsep}{16pt plus 4pt minus 2pt}
\section{Benchmarks and Evaluation}
\label{sec:supp_eval}

\paragraph{Training data.}
PushT uses the 18,685 training and 21 validation trajectories of the TS split.
Cube uses the single-expert dataset with H-JEPA's split of 9,800 training and 200 validation episodes.
TwoRoom uses all 10,000 offline trajectories, following LeWM.
All benchmark models are trained without robot pretraining.

\paragraph{Tasks.}
PushT follows TS's construction of start--goal pairs from held-out trajectories with a 75-step goal offset.
TwoRoom follows LeWM's same-trajectory goal sampling with a 50-step goal offset.
Both use 200 evaluation tasks.
Cube uses H-JEPA's released 50 grasp-centered tasks with a 20-step goal offset.
For every benchmark the interaction budget equals the goal offset, and all methods receive identical start--goal tasks.

\paragraph{Success criteria.}
Success is checked after every environment step, and an episode ends at the first success.
Each benchmark uses the success test of the environment it follows.
TwoRoom follows LeWM: the agent must be within 16 pixels of the goal position.
PushT follows DINO-WM and TS: the stacked agent and block positions must be within 20 pixels of the goal (Euclidean norm over the four coordinates) and the block orientation within $20^\circ$.
Cube follows OGBench, as used by H-JEPA: the cube center must be within 4\,cm of its goal position.
LIBERO uses the environment's success predicate, the conjunction of the task's goal conditions, as in OpenVLA.

\paragraph{Planner settings.}
All methods plan with CEM under the same per-search budget of 300 candidates, 30 elites, and 30 iterations, so that every world model is compared under one optimizer; for HWM and H-JEPA the budget applies at each level.
Our \method plans one five-step action block per search and replans after executing it.
Within this budget, each baseline keeps its own control structure and replanning cadence, with planner settings chosen for the present tasks.
On PushT and Cube, HWM and H-JEPA use the depth that performs best in their papers: two levels on PushT and, on Cube, three for HWM and four for H-JEPA. On TwoRoom, which their papers do not report, both use two levels, following H-JEPA's FourRoom configuration. Both initialize upper levels from their latent-action prior.
Their upper-level horizon is scaled to the goal offset, $\lceil\Delta/10\rceil$, on PushT and TwoRoom, and follows the authors' configuration on Cube.
LeWM plans 15 five-step blocks on PushT with the decreasing-horizon schedule of H-JEPA's configuration and four blocks on Cube; on TwoRoom it uses the authors' five blocks.
TS uses its open-loop CEM planner with a horizon spanning the full goal offset, and simulator-based candidate evaluation is disabled.
TwoRoom's $\beta=5$ was selected from $\{2,5,10,20\}$ on 50 separately sampled tuning tasks, none of which coincides with an evaluation task; manipulation uses $\beta=0$.

\paragraph{Baseline models.}
\Cref{tab:supp_baselines} lists the training of every model in the main benchmark table.
Where the authors release benchmark checkpoints, we evaluate them; otherwise we train with the authors' code and configuration.
HWM follows the implementation released with H-JEPA, which shares one state space across levels; its TwoRoom configuration mirrors H-JEPA's TwoRoom configuration.
\Cref{tab:supp_seeds} reports each of the three training runs.

\begin{table}[t]
\centering
\small
\setlength{\tabcolsep}{4pt}
\begin{tabular}{lll}
\toprule
Method & Benchmark & Training \\
\midrule
TS & PushT & 2 epochs, batch 32 \\
 & TwoRoom & 100k steps, batch 32 \\
 & Cube & 100k steps, batch 128 \\
LeWM & PushT, Cube & author released \\
 & TwoRoom & 10 epochs, batch 128 \\
H-JEPA & PushT, Cube & author released \\
 & TwoRoom & 100k steps, batch 128 \\
HWM & PushT, Cube & author released \\
 & TwoRoom & 100k steps, batch 128 \\
\method (Ours) & all & 100k steps, batch 128 \\
\bottomrule
\end{tabular}
\caption{\textbf{Models in the benchmark comparison.} ``Author released'' denotes checkpoints released by the original authors; the other models are trained with the listed schedule.}
\label{tab:supp_baselines}
\end{table}

\begin{table}[t]
\centering
\small
\setlength{\tabcolsep}{2.2pt}
\begin{tabular}{lccc}
\toprule
& \multicolumn{3}{c}{Success (\%) per training seed} \\
\cmidrule(lr){2-4}
Method & PushT-75 & Cube-20 & TwoRoom-50 \\
\midrule
TS & 1.5 / 4.5 / 3.5 & 26 / 34 / 28 & 71.0 / 73.5 / 75.5 \\
LeWM & 9.5 / 9.5 / 10.0 & 34 / 44 / 46 & 74.5 / 70.0 / 71.0 \\
H-JEPA & 9.5 / 14.5 / 16.5 & 76 / 84 / 74 & 55.5 / 61.5 / 60.0 \\
HWM & 22.0 / 22.0 / 21.5 & 78 / 68 / 76 & 68.5 / 69.0 / 71.0 \\
\method (Ours) & 38.0 / 39.5 / 40.5 & 84 / 86 / 88 & 88.5 / 85.5 / 83.0 \\
\bottomrule
\end{tabular}
\caption{\textbf{Per-seed results of the benchmark comparison.} Each entry lists the three training runs. PushT and TwoRoom use 200 tasks and Cube 50. The main table reports the mean and sample standard deviation of these values.}
\label{tab:supp_seeds}
\end{table}

\section{Model, Training, and Planning}
\label{sec:supp_model}

\paragraph{Architecture.}
\Cref{tab:supp_arch} summarizes the modules.
The spatial code is $s_t\in\mathbb R^{V\times P\times C}$ for $V$ views, $P$ patches per view, and $C=16$ channels; the global head maps each view's code to $D=128$ dimensions, and $g_t\in\mathbb R^{VD}$ concatenates the views.
The world model takes a history of three frames at stride five, with proprioception and actions embedded per patch.
The prior denoises the code $h=5$ environment steps ahead and keyframes at $r_k\in\{0.2,0.4,0.6,0.8\}$, with spans $\Delta$ in multiples of five; each code is represented by its spatial tokens and one global token per view.
The two decoders reconstruct backbone features from spatial codes corrupted with noise of standard deviation 0.3 and from global summaries corrupted at log-SNR five.

\begin{table}[t]
\centering
\scriptsize
\setlength{\tabcolsep}{3pt}
\begin{tabular}{lp{4.3cm}r}
\toprule
Module & Configuration & Params \\
\midrule
Backbone & DINOv2 ViT-S/14, frozen, standardized patch features & 22.1M \\
Projector $P_\theta$ & per-patch MLP, hidden 512, 16 output channels & 2.6M \\
Global head $H$ & linear + batch norm without affine terms, 128 per view & 0.4M \\
World model $F_\psi$ & Transformer, 6 layers, 16 heads, MLP 2048, frame-causal mask, history 3 & 20.1M \\
Prior $G_\phi$ & DiT, 8 layers, width 512, 8 heads & 26.3M \\
Spatial decoder & per-patch, training only & 0.2M \\
Global decoder & MLP $128\to512\to$ feature grid, training only & 38.7M \\
\bottomrule
\end{tabular}
\caption{\textbf{Modules of our \method.} The two decoders are used only in training. Trainable parameters total 88.3M, of which 49.4M are used during planning.}
\label{tab:supp_arch}
\end{table}

\paragraph{Training.}
\Cref{tab:supp_train} lists the settings of the three stages.
The denoising loss is averaged separately over spatial and global dimensions, and the cosine noise schedule is shifted in log-SNR by $\log(256/d)$ for the dimensionality $d$ of each denoised code.

\begin{table}[t]
\centering
\scriptsize
\setlength{\tabcolsep}{2.5pt}
\begin{tabular}{lccc}
\toprule
& Benchmark & Robot pretraining & LIBERO adaptation \\
\midrule
Updates & 100,000 & 198,000 & 10,000 \\
Batch & 128 & 512 & 256 \\
LR (predictor) & $3\cdot10^{-4}$ ($5\cdot10^{-4}$) & $6\cdot10^{-4}$ ($10^{-3}$) & $10^{-4}$ ($10^{-4}$) \\
Warmup & 2,000 & 2,000 & 500 \\
After warmup & constant & constant & constant, then decay \\
Spans (steps) & 5--50 / 5--75 / 5--20 & 5 to episode end & 5 to episode end \\
\bottomrule
\end{tabular}
\caption{\textbf{Training settings.} All stages use AdamW with $\beta=(0.9,0.95)$, weight decay 0.05, gradient clipping 1.0, bfloat16, and EMA decay 0.999. The predictor learning rate applies to the world model. Adaptation decays the rate linearly over the final 10\% of updates. Benchmark spans are listed for TwoRoom, PushT, and Cube.}
\label{tab:supp_train}
\end{table}

\paragraph{Planning.}
\Cref{alg:supp_plan} gives the closed-loop procedure and \cref{tab:supp_plan} its settings.
DDIM sampling uses 50 deterministic steps.
With normalized view weights $w_v$, the spatial and global distances are
\begin{equation}
    d_s(s,s')=\sum_v w_v\frac{\lVert s^{(v)}-s'^{(v)}\rVert_1}{PC},
    \qquad
    d_g(g,g')=\frac{\lVert g-g'\rVert_2^2}{VD}.
\end{equation}
Each term in the planning cost is divided by its value at the current state, $\max\{d_s(s_t,\hat s_{t+h}),\varepsilon\}$ or $\max\{d_g(g_t,g_g),\varepsilon\}$ with $\varepsilon=10^{-6}$, which is fixed during each search.

\begin{algorithm}[t]
\caption{Closed-loop planning with generated subgoals}
\label{alg:supp_plan}
\small
\begin{algorithmic}[1]
\Require goal observation $o_g$, budget $T$, block length $h$
\Statex predicted outcome $\tilde s(a)=F_\psi(\mathcal H_t,a)$ of action block $a$
\State $x_g\gets(P_\theta(\bar E(o_g)),\,H(P_\theta(\bar E(o_g))))$
\State $t\gets0$
\While{$t<T$ and not success}
  \State observe $o_t,q_t$; $x_t\gets(s_t,g_t)$; update history $\mathcal H_t$
  \State $\hat X\sim G_\phi(\cdot\,;x_t,x_g,q_t)$ by DDIM
  \State $\hat s\gets\hat s_{t+h}$ \Comment{subgoal}
  \State $J(a)\gets d(\tilde s(a),\hat s)+\beta\,d(H(\tilde s(a)),g_g)$
  \State $a^\star\gets$ CEM minimization of $J$ over action blocks
  \State execute $a^\star_{t:t+h-1}$; $t\gets t+h$
\EndWhile
\end{algorithmic}
\end{algorithm}

\begin{table}[t]
\centering
\scriptsize
\setlength{\tabcolsep}{3pt}
\begin{tabular}{lcccc}
\toprule
& TwoRoom & PushT & Cube & LIBERO \\
\midrule
Budget (steps) & 50 & 75 & 20 & 220 / 280 \\
Block length $h$ & 5 & 5 & 5 & 5 \\
CEM candidates / elites / iterations & \multicolumn{4}{c}{300 / 30 / 30} \\
Global weight $\beta$ & 5 & 0 & 0 & 0 \\
DDIM steps & \multicolumn{4}{c}{50} \\
\bottomrule
\end{tabular}
\caption{\textbf{Planning settings of our \method.} The LIBERO budget is given for Spatial and Object.}
\label{tab:supp_plan}
\end{table}

\paragraph{Compute.}
All training runs use eight NVIDIA RTX PRO 6000 Blackwell GPUs.
Benchmark training takes 2.0--3.2 hours (16--25 GPU-hours) per model, robot pretraining 35 hours (about 280 GPU-hours), and LIBERO adaptation 0.9 hours (about 7 GPU-hours) per suite.

\section{Ablations and Representation Analysis}
\label{sec:supp_ablation}

\paragraph{Controls.}
The denoising-gradient control detaches spatial codes and global summaries along all diffusion-loss paths, including corrupted inputs, clean targets, and endpoints, while the dynamics and reconstruction losses remain active.
All TwoRoom controls use 100,000 training updates.
\Cref{tab:supp_rooms} splits the TwoRoom results by whether the start and goal lie in the same room.

\begin{table}[t]
\centering
\small
\setlength{\tabcolsep}{4pt}
\begin{tabular}{lccc}
\toprule
& All & Cross-room & Same-room \\
Configuration & (200) & (113) & (87) \\
\midrule
Full model & 177 & 90 & 87 \\
No subgoals & 147 & 61 & 86 \\
No denoising gradients & 122 & 54 & 68 \\
No trajectory diffusion & 90 & 14 & 76 \\
\bottomrule
\end{tabular}
\caption{\textbf{TwoRoom-50 ablations by task type.} Entries count successful tasks. Exact McNemar tests on the paired tasks give $p=2\times10^{-5}$ for the full model against no subgoals (40 tasks solved only by the full model, 10 only by the control), $p=4\times10^{-12}$ against no denoising gradients (62 / 7), and $p=2\times10^{-15}$ for no subgoals against no trajectory diffusion (59 / 2).}
\label{tab:supp_rooms}
\end{table}

\paragraph{Geometry analysis.}
Recorded positions populate an occupancy grid, and Dijkstra's algorithm gives reference shortest-path lengths.
For frozen DINOv2 patch features and our global summaries, we compute Spearman correlations between mean squared distances and these geodesics across sampled pairs and within their farther half.
The distance maps use the recorded frame closest to the right-room center as the goal, report median distances per grid cell, and are rank-normalized for visualization.

\paragraph{Denoising-target ablation.}
With corruption $\widetilde X_u=\alpha_u X+\sigma_u\epsilon$, the three targets are the clean codes $X$, the noise $\epsilon$, and the velocity $v=\alpha_u\epsilon-\sigma_u X$.
The $\epsilon$ and $v$ models use the main TwoRoom recipe and differ only in the regression target, without loss reweighting.
At sampling time, each output is converted to a clean-code estimate, $\widehat X=(\widetilde X_u-\sigma_u\hat\epsilon)/\alpha_u$ or $\widehat X=\alpha_u\widetilde X_u-\sigma_u\hat v$, before the DDIM update, so the planner is unchanged.

\begin{figure*}[t]
\centering
\includegraphics[width=\textwidth,height=0.86\textheight,keepaspectratio]{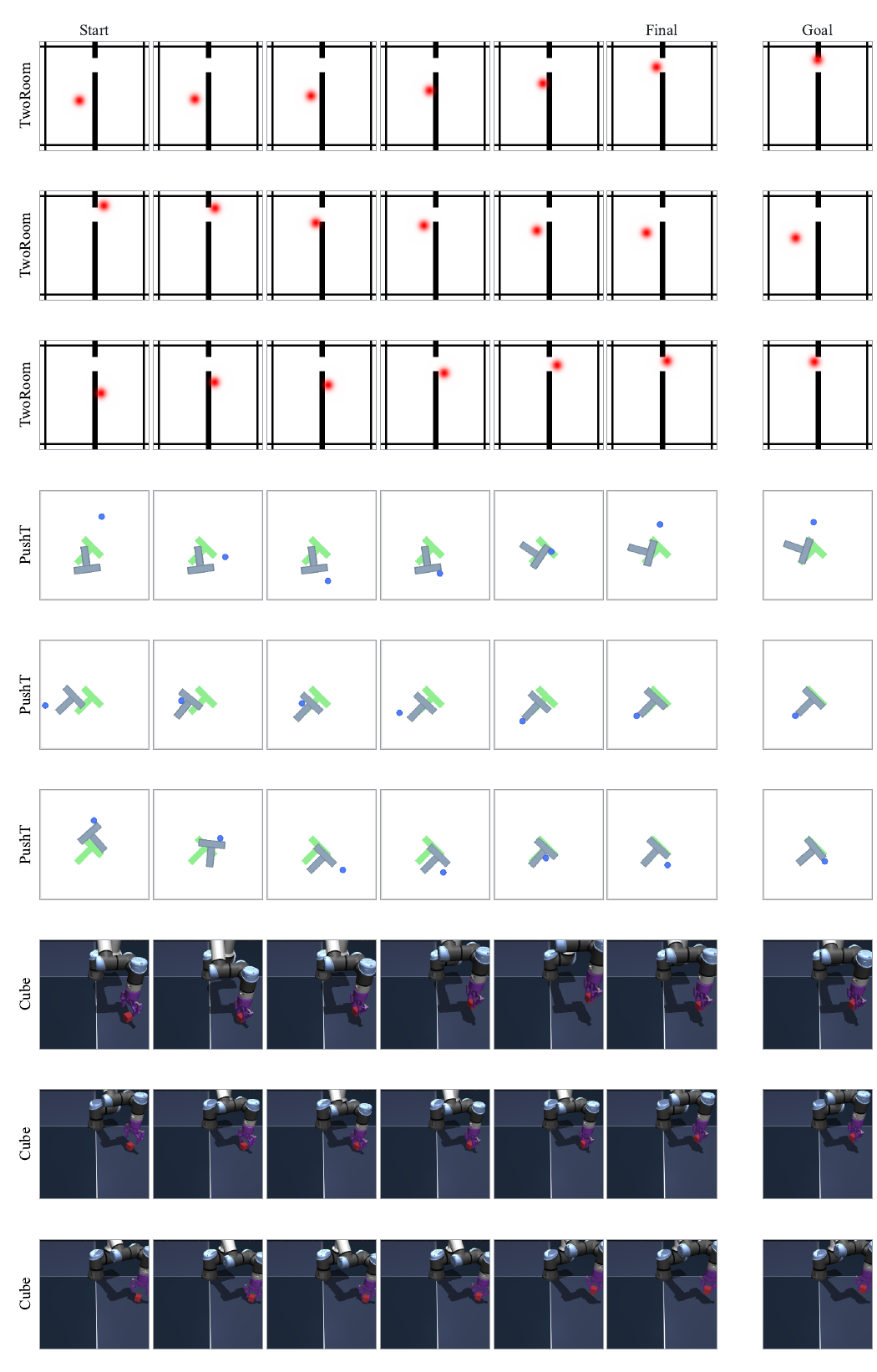}
\caption{\textbf{Additional closed-loop executions.} Each row shows one evaluation task from the start state to the final observation, with the goal image on the right; intermediate columns are evenly spaced in time. The subgoal is regenerated after every five-step action block.}
\label{fig:supp_rollouts}
\end{figure*}

\section{Robot Pretraining and Adaptation}
\label{sec:supp_robot}

\paragraph{Pretraining mixture.}
\Cref{tab:supp_mix} lists the 24 sources: 23 Open X-Embodiment datasets and a 10\% per-task subset of ABC's YAM demonstrations, totaling 101.4 million frames from 1.32 million episodes.
Frames are stored at each source's native control rate, and one model step spans five stored frames.
Sources are sampled in proportion to their frame counts, counting only frames with nonzero actions for DROID.

\begin{table}[t]
\centering
\scriptsize
\setlength{\tabcolsep}{2.5pt}
\begin{tabular}{lrrrcr}
\toprule
Source & Episodes & Frames & \% & Views & Hz \\
\midrule
ABC (YAM, bimanual) & 12,915 & 39,095,999 & 39.95 & 3 & 30 \\
DROID & 95,658 & 27,630,375 & 24.66 & 2 & 15 \\
Kuka & 580,392 & 8,583,978 & 8.77 & 1 & 10 \\
Language Table & 442,226 & 7,045,476 & 7.20 & 1 & 10 \\
BC-Z & 43,264 & 6,015,535 & 6.15 & 1 & 10 \\
Furniture Bench & 5,100 & 3,948,057 & 4.03 & 2 & 10 \\
Fractal (RT-1) & 87,212 & 3,786,400 & 3.87 & 1 & 3 \\
FMB & 8,611 & 1,137,340 & 1.16 & 2 & 10 \\
Dobb-E & 5,208 & 1,139,911 & 1.16 & 1 & 3.75 \\
Bridge & 28,935 & 925,025 & 0.95 & 1 & 5 \\
UT Austin MUTEX & 1,500 & 361,883 & 0.37 & 2 & 20 \\
Stanford HYDRA & 570 & 358,234 & 0.37 & 2 & 10 \\
Austin Sailor & 240 & 353,094 & 0.36 & 2 & 20 \\
Austin Sirius & 559 & 279,939 & 0.29 & 2 & 20 \\
TACO Play & 3,603 & 237,798 & 0.24 & 2 & 15 \\
Berkeley UR5 & 1,000 & 97,939 & 0.10 & 2 & 5 \\
JACO Play & 1,085 & 77,965 & 0.08 & 2 & 10 \\
VIOLA & 150 & 76,324 & 0.08 & 2 & 20 \\
Berkeley Fanuc & 415 & 62,613 & 0.06 & 2 & 10 \\
NYU Franka Play & 456 & 44,875 & 0.05 & 1 & 3 \\
Cable Routing & 1,647 & 42,328 & 0.04 & 2 & 10 \\
Austin BUDS & 50 & 34,112 & 0.03 & 2 & 20 \\
CMU Stretch & 135 & 25,016 & 0.03 & 1 & 10 \\
DLR EDAN & 104 & 8,928 & 0.01 & 1 & 5 \\
\midrule
Total & 1,321,035 & 101,369,144 & 100 & & \\
\bottomrule
\end{tabular}
\caption{\textbf{Robot pretraining mixture.} The \% column gives each source's sampling probability, and views count the cameras used.}
\label{tab:supp_mix}
\end{table}

\paragraph{Heterogeneous inputs.}
States use a unified end-effector representation of position, six-dimensional rotation, and gripper opening, together with the last gripper command, padded to a two-arm layout; actions are padded likewise.
State and action coordinates are standardized per source, and validity masks distinguish missing dimensions from real zeros.
Missing cameras are omitted, and camera and source embeddings identify the available inputs.
Images are resized with padding to $224\times224$ before the frozen backbone.
The final pretrained EMA checkpoint initializes all trainable modules for adaptation, and frozen-feature normalization is inherited.
The scratch control uses the same architecture, objective, and downstream budget, with normalization estimated from the downstream training images.

\paragraph{LIBERO protocol.}
We use the Spatial and Object suites, each with ten tasks, and the no-op-filtered demonstrations re-rendered at $256\times256$ that accompany OpenVLA.
The 10\% training subsets contain 42 and 45 demonstrations, four to five per task, and the 42 and 45 evaluation demonstrations are disjoint from training.
Each episode resets to an evaluation demonstration's initial simulator state, and its final third-person and wrist images form the goal.
Both cameras are rotated by $180^\circ$, as in OpenVLA, and observations pass through the same JPEG encoding as the stored training frames.
The robot is controlled at 20\,Hz with seven-dimensional end-effector actions, and the gripper command is held constant within each five-step block.
Rollouts are capped at 220 steps for Spatial and 280 for Object, following OpenVLA; the longest training demonstrations are 193 and 254 steps.
We fine-tune all trainable modules under the pretraining objective with the visual backbone frozen.

\paragraph{Adaptation data fractions.}
LIBERO-Spatial training subsets are nested prefixes of one fixed per-task permutation, so each fraction contains all smaller ones.
The 5, 10, 20, 30, 40, 50, 60, 70, 80, and 90\% subsets contain 20, 42, 87, 131, 173, 216, 260, 302, 346, and 388 demonstrations, about two to 39 per task.
Every fraction uses the adaptation schedule of \cref{tab:supp_train}, the same 42 held-out episodes, and $\beta=0$.

\paragraph{Cross-embodiment HWM.}
We start from the authors' two-level robot-manipulation configuration, retaining its trainable ViT backbone and hierarchical objectives.
The cross-embodiment port uses the same source mixture, splits, action normalization, validity masks, and available-camera handling as our \method.
Camera embeddings and attention pooling combine the available views, and source embeddings condition both predictors.
Pretraining uses 198,000 updates with batch size 512, and fine-tuning uses 10,000 updates with batch size 256 on the same 10\% subsets.
Its planner follows the authors' PushT and Cube configurations, with an upper-level horizon covering the step cap and replanning after every upper-level step.
During evaluation, HWM receives the same final goal views and holds its gripper command constant within each five-step block.

\paragraph{Goal-conditioned Diffusion Policy.}
The policy uses the same frozen DINOv2 features, source mixture, state and action normalization, validity conventions, and available-camera handling.
Camera tokens are combined by attention pooling.
A conditional U-Net with widths 192/384/768 denoises action chunks of length 16 with 100 DDPM steps and executes five actions per observation.
Unavailable action dimensions are excluded from its loss.
It conditions on the current observation, the final goal images, current proprioception, and source identity.
Pretraining uses 198,000 updates with batch size 512, learning rate $3\times10^{-4}$, 2,000 warmup updates, and a constant rate thereafter.
Adaptation uses 10,000 updates with batch size 256, learning rate $10^{-4}$, 500 warmup updates, and cosine decay.

\section{Additional Qualitative Results}
\label{sec:supp_qualitative}

\Cref{fig:supp_rollouts} shows further successful closed-loop executions of our \method on the three benchmarks, recorded with the main-table checkpoints and planner settings.

\end{document}